%% file: main.tex
\documentclass{article}

\usepackage[final,main]{neurips_2026}
\usepackage[utf8]{inputenc}
\usepackage[T1]{fontenc}
\usepackage{hyperref}
\usepackage{url}
\usepackage{booktabs}
\usepackage{amsfonts}
\usepackage{amsmath}
\usepackage{amssymb}
\usepackage{amsthm}
\usepackage{nicefrac}
\usepackage{microtype}
\usepackage{xcolor}
\usepackage{colortbl}
\usepackage{graphicx}
\usepackage{wrapfig}
\usepackage{array}
\usepackage{natbib}
\bibpunct{[}{]}{,}{n}{}{,}

\newtheorem{assumption}{Assumption}
\newtheorem{proposition}{Proposition}
\newtheorem{theorem}{Theorem}
\definecolor{oursrow}{RGB}{238,238,238}

\title{Multilateral Resistance-Guided Graph Message Passing for Trade Flow Prediction}

\author{%
  Quansi Li \\
  Xiangtan University \\
  Xiangtan, Hunan 411105, China \\
  \texttt{3424219420@qq.com}
  \And
  Haijing Yu \\
  Xiangtan University \\
  Xiangtan, Hunan 411105, China \\
  \texttt{yuhajing1513875@163.com}
}

\begin{document}
\maketitle
\begin{abstract}
Trade flows are a central variable for studying international trade networks and the propagation of policy shocks. Traditional economic models provide theory-grounded representations of bilateral trade flows, but often rely on fixed functional forms, have limited ability to incorporate high-dimensional dyadic features, and do not directly capture trade inertia. Graph neural networks are naturally compatible with networked trade data, yet their aggregation rules are usually weakly interpretable from an economic perspective. We propose MRTGNN, a theory-guided graph neural network whose message-passing layer is motivated by the multilateral-resistance (MRT) fixed-point equations of structural gravity. Theoretically, we give a conditional finite-depth error bound for decoded neural approximations to MRT updates on a compact domain. Empirically, on a panel of 176 countries from 2002 to 2019, ten matched runs show modest, consistent RMSE gains over strong temporal and mechanism-matched baselines, while the Spearman difference from the temporal MLP baseline is not statistically significant. Under China-related tariff shocks, MRTGNN produces a Network Spillover Ratio one order of magnitude higher than a generic graph-attention baseline. Additional evaluations cover forecasts through 2024, sector networks, and gravity-benchmark alignment. These results support theory-guided prediction and interpretable network-sensitivity analysis; the shock responses are predictive sensitivities rather than causal or general-equilibrium effects.
\end{abstract}

\section{Introduction}

One central challenge in trade-flow prediction is to build a model that captures the key factors shaping country-level trade flows and describes how exogenous shocks propagate through the global trade network. The classical gravity model, one of the most widely used empirical tools in international trade, explains trade flows through bilateral factors such as exporter size, importer demand, and bilateral trade costs \cite{tinbergen1962shaping,anderson1979theoretical,bergstrand1985gravity}. The structural gravity model of Anderson and van Wincoop extends this bilateral view to a multilateral one by introducing multilateral resistance terms, which are typically controlled by fixed effects or solved through iterative general-equilibrium procedures \cite{anderson2003gravity,head2014gravity,yotov2016advanced,fally2015structural,dekle2008global}. However, accurate and mechanism-grounded trade-flow prediction in large-scale, high-dimensional, and dynamic global trade networks remains an open problem.

Graph neural networks have recently been used for trade-flow prediction, supply-chain modeling, and other economic network tasks \cite{rincon2023accurate,sellami2024harnessing,chang2025learning}. Generic architectures such as GCN, GraphSAGE, GAT, GATv2, and temporal GNNs provide flexible mechanisms for neighborhood aggregation and dynamic prediction \cite{kipf2017semi,hamilton2017inductive,velickovic2018graph,brody2022attentive,sankar2020dysat}. However, their message-passing rules are usually selected for expressive power rather than derived from economic theory; consequently, the learned aggregation has limited ex ante interpretability. Recent work has begun to introduce gravity priors into neural trade models. Minakawa et al.~\cite{minakawa2022} incorporate a gravity prior into a graph auto-encoder and formulate bilateral trade-flow prediction as graph edge-weight prediction. \textit{Although these models combine graph structure with economic priors, how to formally connect neural aggregation to the core mechanism of structural gravity remains unclear.}

We propose MRTGNN to address this gap. The model has two synergistic components. First, we start from the multilateral-resistance fixed-point equations in structural gravity and embed their structure into graph message passing through three mechanisms: a trade-cost gate, edge-augmented messages, and attention weights constructed from asymmetric message-source and message-destination projections. These mechanisms organize learnable partner aggregation according to economic roles specified before training. Second, we introduce temporal edge features and a bilateral residual pathway. Temporal edge features capture trade inertia and sunk-cost effects, including lagged trade, trade growth, tariff changes, and quantity changes. The bilateral residual pathway preserves direct dyadic gravity factors from raw country features, allowing the final prediction to use both the MRT network path and the direct bilateral path.

We evaluate MRTGNN on a global bilateral trade panel covering 176 countries from 2002 to 2019 against representative baselines spanning gravity models, tree models, MLPs, static GNNs, temporal GNNs, and graph-attention models. MRTGNN+T+R achieves competitive predictive performance, with modest but consistent RMSE gains in ten matched runs; T and R denote temporal edge features and the bilateral residual pathway. The component comparisons support combining temporal features, MRT-guided aggregation, and the bilateral residual pathway, while the mechanism-matched comparison evaluates the joint propagation design. Counterfactual shock experiments further show that MRTGNN produces substantially stronger spillovers under continuous trade-cost perturbations, especially in the China tariff-shock scenario, with additional analyses examining responses across countries and periods.
\section{Related Work}

\paragraph{Structural gravity and quantitative trade.}
The classical gravity equation \cite{tinbergen1962shaping,anderson1979theoretical,bergstrand1985gravity} has been microfounded by structural gravity, which derives bilateral exports from constant elasticity of substitution (CES) preferences and equilibrium multilateral-resistance terms \cite{anderson2003gravity,head2014gravity,yotov2016advanced,fally2015structural,dekle2008global}. Quantitative trade models build on this foundation to perform counterfactual general-equilibrium analysis of tariffs and welfare \cite{arkolakis2012new,costinot2014trade,caliendo2015estimates,amiti2019impact,fajgelbaum2020return}. Estimation typically relies on fixed effects or iterative general-equilibrium (GE) solvers; the resulting models are interpretable but use fixed functional forms and do not naturally exploit high-dimensional dyadic features. Our work keeps the equilibrium-motivated role of multilateral resistance, but recasts its fixed-point computation as a learnable graph message-passing operator for trade-flow prediction and counterfactual spillover analysis.

\paragraph{Machine learning for trade prediction.}
A growing literature applies machine learning, including knowledge graphs and graph neural networks, to bilateral trade prediction and supply-chain modeling \cite{rincon2023accurate,sellami2024harnessing,chang2025learning}. Most generic message-passing architectures, including GCN, GraphSAGE, GAT, GATv2, GIN, and temporal graph models such as DySAT, are designed for general graph tasks rather than trade-specific structure \cite{kipf2017semi,hamilton2017inductive,velickovic2018graph,brody2022attentive,xu2019powerful,sankar2020dysat}. Minakawa et al.~\cite{minakawa2022} introduce a gravity prior into a graph auto-encoder for bilateral trade-flow prediction, but combine the prior with graph aggregation rather than deriving the aggregation rule from the structural-gravity equations. MRTGNN uses the multilateral-resistance updates to organize edge gating, asymmetric message-source/destination projections, and aggregation, assigning economic roles to the propagation components before training.

\paragraph{Theory-guided and equilibrium-based neural networks.}
Beyond the trade domain, several lines of work embed mechanistic structure into neural networks. Deep equilibrium models compute representations as fixed points of a parametric operator \cite{bai2019deep}, providing context for our analysis of finite-depth MRT-style updates. Generic graph message-passing frameworks \cite{scarselli2009graph,gilmer2017neural,battaglia2018relational} provide the architectural language we instantiate. More broadly, explicit geometric structure and comparison-based supervision have been used to shape representations for new intent discovery \cite{tang2024learning} and transferable personality modeling \cite{tang2025towards}, respectively. We complement these approaches by deriving the message-passing form from a domain-specific economic fixed-point system and by providing a conditional finite-depth analysis of decoded neural approximations to multilateral-resistance updates.

\section{Preliminaries}

We first formalize the directed bilateral trade network and the prediction task, then summarize the structural-gravity multilateral-resistance (MRT) fixed-point system that motivates our model. Extended derivations and economic intuition are deferred to Appendix~\ref{app:prelim}.

\subsection{Directed Bilateral Trade Network and Prediction Task}

We consider $N$ countries indexed by $\mathcal{V}=\{1,\ldots,N\}$. For each year $t$, the global trade system is represented as a directed graph $\mathcal{G}^{t}=(\mathcal{V},\mathcal{E}^{t})$, where each directed edge $(i,j)\in\mathcal{E}^{t}$ represents exports from country $i$ to country $j$. Each country $i$ has a node feature vector $\mathbf{x}_i^t\in\mathbb{R}^{d_x}$ encoding macro variables (GDP, population, imports, exports), and each directed edge has a feature vector $\mathbf{e}_{ij}^t\in\mathbb{R}^{d_e}$ encoding trade-cost and dynamic variables (tariffs, FTAs, distance, lagged trade, trade growth). Let $X_{ij}^{t+1}$ denote exports from $i$ to $j$ in year $t+1$. The prediction target is the log-transformed flow $y_{ij}^{t+1}=\log(1+X_{ij}^{t+1})$, and the model takes the form $\hat{y}_{ij}^{t+1}=f_{\theta}(\mathcal{G}^{t},\mathbf{x}_i^t,\mathbf{x}_j^t,\mathbf{e}_{ij}^{t})$, trained by minimizing squared error on $\mathcal{D}_{\mathrm{train}}$.

\subsection{Structural Gravity and the Multilateral-Resistance Fixed Point}

The structural gravity model writes bilateral exports as $X_{ij}=(Y_iE_j/Y_W)(t_{ij}/(P_i\Pi_j))^{1-\sigma}$, where $Y_i$ is exporter output, $E_j$ is importer expenditure, $Y_W$ is world output, $t_{ij}>0$ is bilateral trade cost, $\sigma>1$ is the elasticity of substitution, and $P_i,\Pi_j$ are outward and inward multilateral-resistance terms. MRTs are not exogenous: they solve the fixed-point system
\begin{equation}\label{eq:mrt}
P_i^{1-\sigma}=\sum_j\!\left(\tfrac{t_{ij}}{\Pi_j}\right)^{1-\sigma}\!\tfrac{E_j}{Y_W},\qquad
\Pi_j^{1-\sigma}=\sum_i\!\left(\tfrac{t_{ij}}{P_i}\right)^{1-\sigma}\!\tfrac{Y_i}{Y_W}.
\end{equation}

These equations show that each country's MRT depends on all partners' resistance states and bilateral trade costs. Let $p_i=\log P_i$, $\pi_j=\log\Pi_j$, and $\mathbf z=(p_1,\ldots,p_N,\pi_1,\ldots,\pi_N)^\top$. Section~\ref{sec:theory} defines the full-support log-MRT update and a fixed normalization. Edge-dependent trade costs, directional partner aggregation, and repeated updating provide the structural motivation for MRTGNN.

\begin{figure}[!t]
    \centering
    \includegraphics[width=1.0\linewidth]{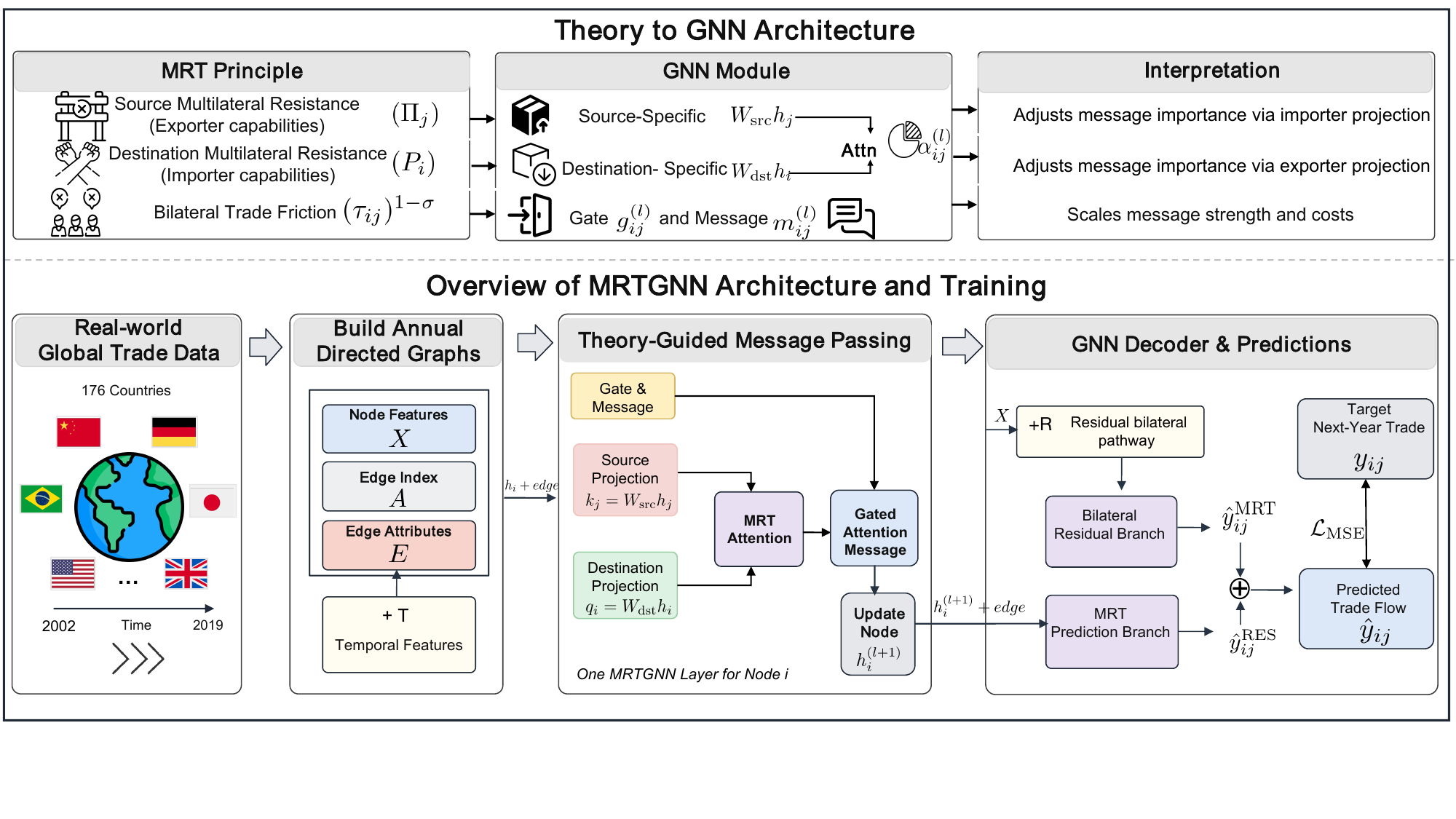}
\caption{Architecture of MRTGNN. The top panel shows how structural-gravity components are mapped to GNN operations, where multilateral resistance terms are modeled by asymmetric attention-based node projections and bilateral trade friction is modeled by edge-conditioned gates and messages. The bottom panel shows the full prediction pipeline: yearly directed trade graphs over 176 countries are processed by stacked MRTGNN layers, and an MRT branch is combined with a bilateral residual branch to predict trade flows.}
    \label{fig:method}
\end{figure}

\subsection{Graph Message Passing as MRT Iteration}

Graph neural networks update node representations by aggregating neighbor messages \cite{scarselli2009graph,gilmer2017neural,battaglia2018relational}: $\mathbf{h}_i^{(\ell+1)}=\operatorname{AGG}(\{\operatorname{MSG}(\mathbf{h}_j^{(\ell)},\mathbf{e}_{ij}):j\in\mathcal{N}(i)\})$; MRT iteration repeatedly aggregates information from all trade partners. This correspondence motivates our method: we translate MRT fixed-point aggregation into a learnable message-passing layer that updates country representations through economically structured partner aggregation.

\section{Method}

We formulate trade-flow prediction as a theory-guided graph learning problem, then introduce the MRTGNN layer (Figure~\ref{fig:method}) and the prediction head with bilateral residual pathway. Detailed component-by-component motivation, the explicit Log-Sum-Exp connection, and additional design discussions are given in Appendix~\ref{app:method}.

\subsection{MRTGNN: A Theory-Guided Message-Passing Layer}

Given the layer-$\ell$ country embedding $\mathbf{h}_i^{(\ell)}\in\mathbb{R}^{d}$ and directed edge feature $\mathbf{e}_{ij}$, MRTGNN updates node $i$ as
\begin{equation}\label{eq:MRTGNN}
\mathbf{h}_i^{(\ell+1)}
=
\varphi\!\left(\sum_{j\in\mathcal{N}(i)}\alpha_{ij}^{(\ell)}\,g(\mathbf{e}_{ij})\,\big(\mathbf{W}_V\mathbf{h}_j^{(\ell)}+\mathbf{W}_E\mathbf{e}_{ij}\big)\right),
\end{equation}

where $\varphi(\cdot)$ is a nonlinearity and $\alpha_{ij}^{(\ell)}$ is an attention weight. The vector $\mathbf h_i^{(\ell)}$ is a learned high-dimensional trade-network representation motivated by outward and inward MRT roles. MRTGNN organizes three familiar message-passing mechanisms around this economic structure.

\paragraph{Trade-cost gate.}
The structural factor $t_{ij}^{1-\sigma}$ motivates an edge-dependent gate $g(\mathbf e_{ij})=\operatorname{sigmoid}(\mathbf W_g\mathbf e_{ij})$. The gate modulates message magnitude using bilateral features, while attention normalizes relative influence across partners.

\paragraph{Asymmetric message-source/destination projections.}
International trade is directional, while MRT aggregation updates a focal country from partner information. Following attention-based message passing \cite{velickovic2018graph,brody2022attentive}, we use distinct projections to compute
\begin{equation}
\eta_{ij}^{(\ell)}=\mathbf a^\top\!\operatorname{LeakyReLU}\!\big(\mathbf W_{\mathrm{src}}\mathbf h_j^{(\ell)}+\mathbf W_{\mathrm{dst}}\mathbf h_i^{(\ell)}+\mathbf W_{\mathrm{edge}}\mathbf e_{ij}\big),\qquad
\alpha_{ij}^{(\ell)}=\operatorname{softmax}_{j}(\eta_{ij}^{(\ell)}).
\end{equation}
Here $j$ is the message source, or trade partner, and $i$ is the message destination, or focal country. These roles refer to message direction rather than exporter/importer direction. The theoretical outward and inward updates below use distinct row and column sums.

\paragraph{Edge-augmented messages.}
The message content $\mathbf{m}_{ij}^{(\ell)}=\mathbf{W}_V\mathbf{h}_j^{(\ell)}+\mathbf{W}_E\mathbf{e}_{ij}$ lets bilateral trade-cost and dynamic features influence both \emph{which} partners are weighted and \emph{what} they transmit, paralleling the dual role of $t_{ij}$ in Eq.~\eqref{eq:mrt}.

\paragraph{Connection to the Log-Sum-Exp MRT operator.}
Before gauge normalization, the outward update is $[\mathcal U(\mathbf z)]_i=\frac{1}{1-\sigma}\log\sum_j\tau_{ij}q_j$, where $\tau_{ij}=t_{ij}^{1-\sigma}$ and $q_j=\exp((\sigma-1)\pi_j)s_j$. The relative partner allocation is $q_j/\sum_kq_k$. This motivates normalized attention and a separate bilateral gate, but recovering the full Log-Sum-Exp update also requires its unnormalized scale and outer transformation. Table~\ref{tab:MRTGNN_correspondence} summarizes these design roles. Representability of the complete update is an explicit assumption of the conditional analysis below.

\begin{table}[t]
\centering
\small
\caption{Design correspondences between structural gravity and MRTGNN.}
\label{tab:MRTGNN_correspondence}
\begin{tabular}{p{0.46\linewidth}p{0.46\linewidth}}
\toprule
\textbf{Structural gravity component} & \textbf{MRTGNN component} \\
\midrule
Trade-cost weight $t_{ij}^{1-\sigma}$ & Trade-cost gate $g(\mathbf{e}_{ij})$ \\
Normalized partner-share allocation $q_j/\sum_kq_k$ & Attention weight $\alpha_{ij}^{(\ell)}$ \\
Directional MRT dependencies & Asymmetric message projections $(\mathbf{W}_{\mathrm{src}},\mathbf{W}_{\mathrm{dst}})$ \\
Bilateral trade-cost features & Edge-augmented message $\mathbf{W}_E\mathbf{e}_{ij}$ \\
Repeated MRT-style updating & Stacked message-passing layers \\
Outer continuous transformation & Idealized decoded readout in the analysis \\
\bottomrule
\end{tabular}
\end{table}

\subsection{Inference Framework}

\paragraph{Dynamic full-graph aggregation.}
We use $\mathcal N(i)=\mathcal V\setminus\{i\}$ for international message passing. The full structural-gravity operator analyzed in Section~\ref{sec:theory} also includes domestic terms. We further include temporal edge features, including lagged trade, trade growth, tariff changes, lagged quantity, and quantity growth, so that aggregation depends on static bilateral conditions, trade persistence, and recent trade dynamics. In the full model MRTGNN+T+R, $T$ denotes these temporal edge features.

\paragraph{MRT-informed prediction head.}
After $L$ MRTGNN layers, we form the MRT-path prediction as
$\hat{y}_{ij}^{\mathrm{MRT}}
=
\mathrm{MLP}_{\mathrm{edge}}
([\mathbf{h}_i^{(L)}\|\mathbf{h}_j^{(L)}\|\mathbf{e}_{ij}])$.
We then add a bilateral residual pathway
$\hat{y}_{ij}^{\mathrm{res}}
=
\mathrm{MLP}_{\mathrm{res}}
([\mathbf{x}_i^t\|\mathbf{x}_j^t])$
to preserve a direct gravity channel from raw country features.
This pathway is useful when network effects are weak or when graph aggregation smooths out local dyadic signals.
The final prediction is
$\hat{y}_{ij}
=
\hat{y}_{ij}^{\mathrm{MRT}}
+
\hat{y}_{ij}^{\mathrm{res}}$.
The residual is applied in the prediction head.
\paragraph{Training and counterfactual inference.}
The model is trained by minimizing the mean squared prediction error. Once trained, MRTGNN supports next-year trade-flow prediction and predictive counterfactual analysis by perturbing node or edge features at inference time, including tariffs, embargo-style edge-feature masking, and country-level GDP features. A single forward pass yields direct and higher-order prediction changes with the remaining macroeconomic state held fixed. Full counterfactual protocols are given in Appendix~\ref{app:cf}.

\section{Theoretical Analysis}\label{sec:theory}

We formalize a conditional connection between neural updates and MRT iteration, complementing the neural fixed-point perspective \cite{bai2019deep}. The one-step statement assumes an idealized expressive decoded operator class; the finite-depth bound concerns compositions of those decoded operators. Full conditions and proofs are in Appendix~\ref{app:proofs}.

\subsection{MRT Fixed-Point Operator}

Let $\tau_{ij}=t_{ij}^{1-\sigma}$, $s_j=E_j/Y_W$, $r_i=Y_i/Y_W$, and $\mathbf z=(p_1,\ldots,p_N,\pi_1,\ldots,\pi_N)^\top$. The full-support raw log-MRT update is
\begin{equation}\label{eq:mrt-op}
[\mathcal U(\mathbf z)]_i=\tfrac{1}{1-\sigma}\log\sum_{j=1}^{N}\tau_{ij}\exp((\sigma-1)z_{N+j})s_j,\quad
[\mathcal U(\mathbf z)]_{N+j}=\tfrac{1}{1-\sigma}\log\sum_{i=1}^{N}\tau_{ij}\exp((\sigma-1)z_i)r_i.
\end{equation}
These sums include domestic terms, as in Eq.~\eqref{eq:mrt}. For the analysis, set $\mathcal T=\mathcal R\circ\mathcal U$, where $\mathcal R$ fixes $p_1=0$ (Appendix~\ref{app:prelim}). This gauge fixes the scale convention.

\subsection{Assumptions}

We use six assumptions, detailed in Appendix~\ref{app:proofs}: (A1)--(A2) positive, uniformly bounded trade costs and economic shares; (A3) a chosen compact normalized domain $\mathcal K$; (A4) a Lipschitz constant $K$ for $\mathcal T$ on $\mathcal K$; (A5) exact and approximate trajectories remain in $\mathcal K$ for the finite horizon considered; and (A6) uniform density of an idealized decoded operator class in the continuous maps on $\mathcal K$. A6 specifies the idealized decoded expressivity used in Proposition~\ref{prop:one}.

\subsection{Approximation Results}

\begin{proposition}[Conditional one-step representation]\label{prop:one}
Under (A1), (A2), (A3), and (A6), for every $\epsilon>0$ there exists a decoded map $\widetilde{\mathcal T}=\psi\circ F_\theta\circ\phi$ in the idealized class such that
$\sup_{\mathbf z\in\mathcal K}\|\widetilde{\mathcal T}(\mathbf z)-\mathcal T(\mathbf z)\|\le\epsilon$.
\end{proposition}
\noindent\emph{Sketch.} Positive bounded weights make the log-sum updates continuous on the compact domain. The gauge map is continuous, and A6 supplies the stated approximation.

\begin{theorem}[Finite-depth decoded-update error]\label{thm:multi}
Under (A3)--(A5), suppose decoded updates $\widetilde{\mathcal T}_\ell$ satisfy $\sup_{\mathbf u\in\mathcal K}\|\widetilde{\mathcal T}_\ell(\mathbf u)-\mathcal T(\mathbf u)\|\le\epsilon_\ell$. For an initial state $\mathbf z\in\mathcal K$ whose trajectories satisfy A5,
\begin{equation}\label{eq:err-bound}
\big\|\widetilde{\mathcal T}_L\circ\cdots\circ\widetilde{\mathcal T}_1(\mathbf z)-\mathcal T^L(\mathbf z)\big\|
\le\sum_{\ell=1}^{L}K^{L-\ell}\epsilon_\ell.
\end{equation}
\end{theorem}
\noindent\emph{Sketch.} On the stated trajectories, the triangle inequality and A4 give $E_\ell\le\epsilon_\ell+KE_{\ell-1}$, with $E_0=0$.

The bound concerns decoded compositions. An uninterrupted latent-layer stack inherits it under the encoding/readout compatibility condition in Appendix~\ref{app:proofs}. If $K<1$ and $\epsilon_\ell\le\epsilon$ uniformly, its right-hand side is at most $\epsilon(1-K^L)/(1-K)$.

\section{Experiments}

We evaluate MRTGNN on next-year bilateral trade-flow prediction and on counterfactual shock propagation, organized around three questions: \textbf{Q1} (Predictive performance) does MRTGNN improve over strong econometric, tabular, generic GNN, and temporal GNN baselines? \textbf{Q2} (Component contribution) which components drive the improvement, beyond temporal features or model capacity? \textbf{Q3} (Counterfactual spillover) does the model propagate trade shocks through the network in a way pairwise models and generic GNNs do not? Predictive accuracy alone is not sufficient: a model can fit historical trade well from lagged dyadic features yet fail to propagate policy shocks.

\subsection{Evaluation Setup}

\paragraph{Data and split.} We construct a directed country-level trade panel covering 176 countries from 2002 to 2019. Yearly snapshots are directed graphs with country-year macroeconomic node features, dyad-year trade-cost edge features, time-invariant country attributes, and next-year trade-flow targets. The raw 2002--2019 panel contains 554{,}400 directed dyad-year records. The supervised dataset uses feature years 2002--2018 and contains 523{,}600 observations with 23 features per observation; the target is $\log(1+\mathrm{trade}_{t+1})$. We split by feature year: train 2002--2013, validation 2014--2015, test 2016--2018. Continental coverage appears in Figure~\ref{fig:continent_distribution}; sources \cite{gaulier2010baci,conte2022cepii,dur2014design} and details are in Appendix~\ref{app:data}.

\begin{wrapfigure}{r}{0.40\textwidth}
\vspace{-1.0em}
\centering
\includegraphics[width=\linewidth]{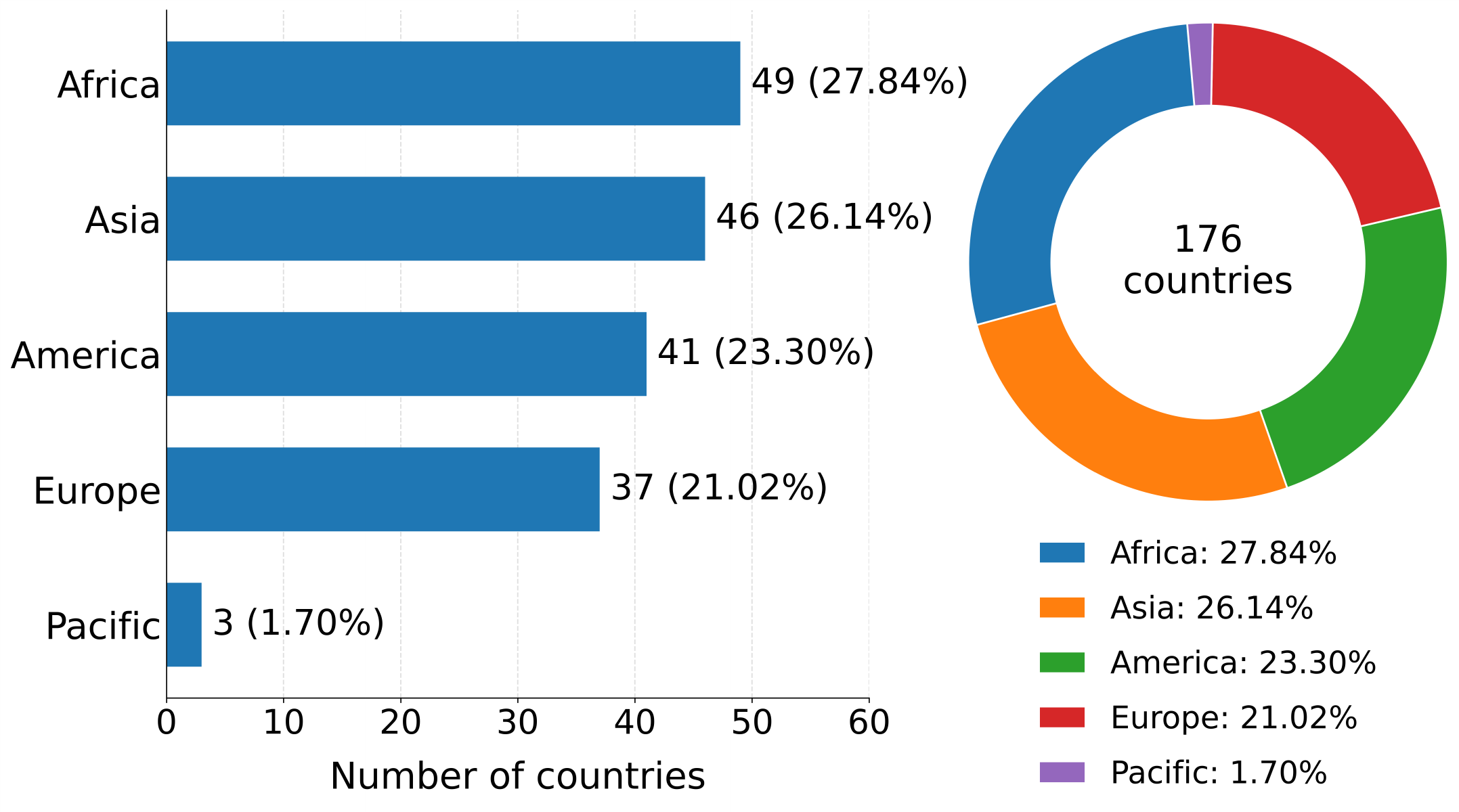}
\caption{Continental coverage of the 176-country panel.}
\label{fig:continent_distribution}
\vspace{-1.2em}
\end{wrapfigure}

\paragraph{Baselines and metrics.} We compare MRTGNN+T+R against econometric, tabular, static GNN, attention GNN, and temporal GNN families \cite{breiman2001random,friedman2001greedy,kipf2017semi,hamilton2017inductive,xu2019powerful,velickovic2018graph,brody2022attentive,sankar2020dysat}. Tables~\ref{tab:extended_main_results} and~\ref{tab:main_results} retain the original three-seed cross-family and component evaluations. The reliability assessment uses a separate set of ten matched runs, excluding the original three seeds (Table~\ref{tab:ttest}); these estimates supersede the corresponding three-seed estimates for inference. We report RMSE, MAE, $R^2$, and Spearman correlation, with configurations in Appendix~\ref{app:baselines}.

\subsection{Main Predictive Results}

Table~\ref{tab:extended_main_results} reports competitive performance across the original baseline suite on the 2016--2018 test set. Absolute gains are modest because trade is highly persistent (Appendix~\ref{app:data}). The separate ten-run evaluation provides the basis for our reliability claims.

\paragraph{Statistical significance.}
Ten matched runs give RMSE $1.3832\pm0.0034$ for MRTGNN+T+R, versus $1.3921\pm0.0023$ for MLP+T and $1.3926\pm0.0065$ for the mechanism-matched GATv2+T+R. The paired improvements have positive 95\% confidence intervals, with wins in 10/10 and 9/10 runs, respectively (Table~\ref{tab:ttest}). Against MLP+T, $R^2$ improves in all ten runs, while its Spearman difference is not statistically significant. Appendix~\ref{app:matched_runs} reports additional uncertainty estimates. Frozen 2020--2024 forecasts, sector and country-group analyses, and allocation diagnostics are summarized in Appendix~\ref{app:rebuttal}; the latter show closer gravity-benchmark alignment for MRTGNN than matched GATv2 (Spearman $0.500$ versus $0.300$).

\begin{table}[t]
\centering
\caption{Original cross-family comparison on feature-year test set 2016--2018. Mean $\pm$ std over three seeds; the focal ten-run comparison is in Table~\ref{tab:ttest}. GNNs share the data and evaluation protocol; residual pathways and temporal wrappers differ as indicated by the model variants. Gray row: our model. Bold: best per column.}
\label{tab:extended_main_results}
\resizebox{\linewidth}{!}{%
\begin{tabular}{llccc}
\toprule
\textbf{Type} & \textbf{Model} & RMSE $\downarrow$ & $R^2$ $\uparrow$ & Spearman $\uparrow$ \\
\midrule
Econometric & Gravity & $1.4639 \pm 0.0000$ & $0.9092 \pm 0.0000$ & $0.8913 \pm 0.0000$ \\
Tree & RF+T & $1.4071 \pm 0.0002$ & $0.9161 \pm 0.0000$ & $0.9025 \pm 0.0000$ \\
Tree & GBDT+T & $1.3978 \pm 0.0006$ & $0.9172 \pm 0.0001$ & $0.9038 \pm 0.0001$ \\
Neural & MLP & $1.4469 \pm 0.0008$ & $0.9113 \pm 0.0001$ & $0.8985 \pm 0.0003$ \\
Neural & MLP+T & $1.3913 \pm 0.0014$ & $0.9180 \pm 0.0002$ & $0.9036 \pm 0.0005$ \\
Static GNN & GCN+T & $1.4104 \pm 0.0057$ & $0.9157 \pm 0.0007$ & $0.8998 \pm 0.0007$ \\
Static GNN & SAGE+T & $1.3868 \pm 0.0006$ & $0.9185 \pm 0.0001$ & $0.9030 \pm 0.0002$ \\
Static GNN & GIN+T & $1.5539 \pm 0.0116$ & $0.8977 \pm 0.0015$ & $0.8959 \pm 0.0013$ \\
Static GNN & GAT+T (v1) & $1.4148 \pm 0.0182$ & $0.9151 \pm 0.0022$ & $0.9009 \pm 0.0011$ \\
Temporal GNN & GCN-GRU & $1.9383 \pm 0.4176$ & $0.8334 \pm 0.0728$ & $0.8769 \pm 0.0161$ \\
Temporal GNN & GAT-GRU & $1.4607 \pm 0.0053$ & $0.9096 \pm 0.0007$ & $0.8951 \pm 0.0006$ \\
Temporal GNN & DySAT & $1.4480 \pm 0.0140$ & $0.9111 \pm 0.0017$ & $0.8981 \pm 0.0009$ \\
Ours & MRTGNN+T & $1.3840 \pm 0.0062$ & $0.9188 \pm 0.0007$ & $0.9029 \pm 0.0003$ \\
\rowcolor{oursrow} Ours & MRTGNN+T+R & $\mathbf{1.3773 \pm 0.0024}$ & $\mathbf{0.9196 \pm 0.0003}$ & $\mathbf{0.9049 \pm 0.0002}$ \\
\bottomrule
\end{tabular}
}
\end{table}

\begin{table}[t]
\centering
\small
\caption{Focal comparison over ten new matched seeds, excluding the original three, on feature-year test set 2016--2018. RMSE is mean $\pm$ standard deviation. $\Delta$ is baseline minus MRTGNN RMSE; positive values favor MRTGNN. CI: paired 95\% confidence interval. GATv2+T is descriptive; GATv2+T+R is the mechanism-matched control.}
\label{tab:ttest}
\begin{tabular}{lcccc}
\toprule
Model & RMSE & $\Delta$ & 95\% CI & Wins \\
\midrule
MLP+T & $1.3921\pm0.0023$ & 0.00890 & $[0.00625,0.01156]$ & 10/10 \\
GATv2+T+R & $1.3926\pm0.0065$ & 0.00942 & $[0.00349,0.01535]$ & 9/10 \\
GATv2+T & $1.3874\pm0.0059$ & 0.00420 & --- & --- \\
\rowcolor{oursrow} MRTGNN+T+R & $1.3832\pm0.0034$ & --- & --- & --- \\
\bottomrule
\end{tabular}
\end{table}

\subsection{Ablation: Component Contribution}\label{sec:ablation}

Table~\ref{tab:main_results} retains the original component comparison. MLP improves over Gravity, and temporal features substantially improve MLP, supporting the use of nonlinear interactions and trade persistence. MLP+T has the lowest MAE in this comparison. MRTGNN+T+R improves on MRTGNN+T in this evaluation, supporting a direct bilateral residual pathway alongside network aggregation. The ten-seed comparison against GATv2+T+R (Table~\ref{tab:ttest}) is the focal operator comparison: both models include temporal features and the residual pathway. Their total parameter counts are close (55,114 versus 53,873), while MRTGNN exhibits a modest, consistent RMSE gain. Further discussion is in Appendix~\ref{app:ablation}.

\begin{table}[t]
\small
\centering
\caption{Original component-comparison ablation on feature-year test set 2016--2018. Mean $\pm$ std over three seeds. Lower RMSE/MAE is better; higher $R^2$/Spearman is better. Gray rows: MRTGNN variants. Bold: best per column.}
\label{tab:main_results}
\resizebox{\linewidth}{!}{%
\begin{tabular}{lcccc}
\toprule
\textbf{Model} & RMSE $\downarrow$ & MAE $\downarrow$ & $R^2$ $\uparrow$ & Spearman $\uparrow$ \\
\midrule
Gravity & $1.4639 \pm 0.0000$ & $0.9534 \pm 0.0000$ & $0.9092 \pm 0.0000$ & $0.8913 \pm 0.0000$ \\
MLP & $1.4469 \pm 0.0008$ & $0.9100 \pm 0.0062$ & $0.9113 \pm 0.0001$ & $0.8985 \pm 0.0003$ \\
MLP+T & $1.3913 \pm 0.0014$ & $\mathbf{0.8624 \pm 0.0013}$ & $0.9180 \pm 0.0002$ & $0.9036 \pm 0.0005$ \\
GATv2 & $1.4450 \pm 0.0140$ & $0.9170 \pm 0.0171$ & $0.9115 \pm 0.0017$ & $0.8972 \pm 0.0012$ \\
GATv2+T+R & $1.3958 \pm 0.0070$ & $0.8955 \pm 0.0080$ & $0.9174 \pm 0.0008$ & $0.9023 \pm 0.0013$ \\
MRTGNN+T & $1.3840 \pm 0.0062$ & $0.8746 \pm 0.0130$ & $0.9188 \pm 0.0007$ & $0.9029 \pm 0.0003$ \\
\rowcolor{oursrow} MRTGNN+T+R & $\mathbf{1.3773 \pm 0.0024}$ & $0.8676 \pm 0.0070$ & $\mathbf{0.9196 \pm 0.0003}$ & $\mathbf{0.9049 \pm 0.0002}$ \\
\bottomrule
\end{tabular}
}
\end{table}

\subsection{Counterfactual Spillover Analysis}

We evaluate predictive network sensitivities by modifying inputs at inference time while holding the remaining macroeconomic state fixed. We consider three shocks: (i)~Russia trade embargo, by masking edge features on Russia--Western trade links with a 24-country sanctions coalition; (ii)~China-related tariff shock, by tripling tariffs on China-related edges involving 12 major economies (Appendix~\ref{app:cf} lists both country sets); and (iii)~China node contraction, by contracting China's GDP, export, and import feature values by 30\%. They cover edge-feature masking, continuous edge-cost perturbation, and node-level macro perturbation. The main metric is the Network Spillover Ratio,
$\mathrm{NSR}=|\Delta_{\mathrm{spillover}}|/|\Delta_{\mathrm{direct}}|$, where each $\Delta$ sums signed log-prediction changes over direct or spillover dyads. The ratio is defined for nonzero aggregate direct change; pairwise models then have $\mathrm{NSR}=0$ by construction. It measures net propagation and permits cancellation.

\begin{table}[t]
\centering
\small
\caption{Network Spillover Ratio (NSR) under three counterfactual shocks. Higher NSR indicates greater relative net propagation. Pairwise MLP+T has zero spillover. Bold marks the largest NSR per scenario.}
\label{tab:cf_nsr}
\resizebox{\linewidth}{!}{%
\begin{tabular}{lccc}
\toprule
\textbf{Model} & Russia embargo (feature mask) & China-related tariff (edge cost) & China node features $-30\%$ \\
\midrule
MLP+T & $0.0000$ & $0.0000$ & $0.0000$ \\
GCN+T & $\approx 0$ & $\approx 0$ & $0.0000$ \\
GATv2+T+R & $\mathbf{0.0025}$ & $0.0215$ & $0.0000$ \\
\rowcolor{oursrow} MRTGNN+T+R & $0.0008$ & $\mathbf{0.2426}$ & $0.0000$ \\
\bottomrule
\end{tabular}%
}
\end{table}

Table~\ref{tab:cf_nsr} reports NSR for the three shocks. The largest qualitative difference appears under the China-related tariff shock, where MRTGNN+T+R reaches $\mathrm{NSR}=0.2426$ versus $0.0215$ for GATv2+T+R (an $\approx 11.3\times$ gap) and $\approx 0$ for GCN+T. This tests sensitivity of the joint MRT-guided propagation design to continuous bilateral trade-cost perturbations. Under the Russia embargo, GATv2+T+R yields a slightly higher NSR ($0.0025$) than MRTGNN+T+R ($0.0008$); this feature-masking intervention provides a separate boundary stress test. Under the China node contraction, all evaluated models give zero NSR under the current edge-level decomposition, reflecting that NSR with edge-level direct sets is less informative for node-level perturbations. Appendix~\ref{app:cf} gives the original protocols. The expanded seven-economy analysis separates focal-country and third-country node responses and reports selected country-period tariff comparisons (Appendix~\ref{app:multi_country}).

\section{Conclusion}

We proposed MRTGNN, a theory-guided graph neural network for bilateral trade-flow prediction. Its message-passing layer combines trade-cost gating, asymmetric message-source/destination projections, and edge-augmented messages; the full model adds temporal features and a bilateral residual pathway. On a panel of 176 countries, MRTGNN+T+R achieves modest, consistent RMSE gains over strong temporal and mechanism-matched controls in ten new matched runs. Extended evaluations show competitive forecasts through 2024 and closer alignment of learned allocations with a structural-gravity benchmark, while a generic transformer attains slightly lower point RMSE. The MRT correspondence provides a design principle and a conditional approximation analysis. Shock experiments support interpretable predictive network-sensitivity analysis under prescribed perturbations with the remaining macroeconomic state held fixed.

\begin{ack}
This research was supported by the China Postdoctoral Science Foundation (General Program, Grant No. 2024M752688). The authors declare no competing interests.
\end{ack}

\bibliographystyle{unsrtnat}
\bibliography{references_checked}

\appendix

\section{Extended Preliminaries}\label{app:prelim}

\paragraph{Economic intuition for multilateral resistance.}
Multilateral resistance terms show that trade between countries $i$ and $j$ depends not only on their bilateral cost $t_{ij}$, but also on how difficult it is for both countries to trade with all other potential partners. Bilateral trade is therefore not an isolated country-pair relation but a systemic outcome embedded in the global trade network. Intuitively, MRT is a relative-accessibility or normalization factor: $t_{ij}$ alone describes the direct difficulty of trading between $i$ and $j$, but does not say whether this relationship remains attractive relative to other partners. If only two countries exist, they may trade heavily even at high bilateral cost; introducing a third low-cost partner dilutes the original relation. MRT captures exactly this effect: $P_i$ and $\Pi_j$ are equilibrium adjustment terms that place bilateral costs within the system of alternative trade opportunities.

\paragraph{Scale indeterminacy and normalization.}
The transformation $(\mathbf p,\boldsymbol\pi)\mapsto(\mathbf p+c\mathbf1,\boldsymbol\pi-c\mathbf1)$ leaves every $p_i+\pi_j$ unchanged. For the theoretical analysis we choose the linear gauge map $\mathcal R(\mathbf p,\boldsymbol\pi)=(\mathbf p-p_1\mathbf1,\boldsymbol\pi+p_1\mathbf1)$, with normalized state space $\mathcal H=\{(\mathbf p,\boldsymbol\pi):p_1=0\}$, and define $\mathcal T=\mathcal R\circ\mathcal U$. The compact domain is chosen independently of this gauge.

\paragraph{Structural motivation.}
The raw full-support update $\mathcal U$ has edge-dependent trade-cost weights, distinct outward and inward dependencies, and repeated partner aggregation. These features motivate the gate, asymmetric message projections, and layer stacking.

\section{Method Details}\label{app:method}

\paragraph{High-dimensional MRT state.}
The vector $\mathbf h_i^{(\ell)}$ is a learned trade-network representation. Following the message-direction convention, $\mathbf W_{\mathrm{src}}\mathbf h_j^{(\ell)}$ represents the partner, or message source, and $\mathbf W_{\mathrm{dst}}\mathbf h_i^{(\ell)}$ the focal country, or message destination.

\paragraph{Trade-cost gate vs.\ attention.}
The gate $g(\mathbf e_{ij})=\operatorname{sigmoid}(\mathbf W_g\mathbf e_{ij})$ modulates message magnitude, while softmax attention redistributes relative influence across partners. For $q_j=\exp((\sigma-1)\pi_j)s_j$, the structural sum $\sum_j\tau_{ij}q_j$ combines relative partner weights $q_j/\sum_kq_k$ with the scale $\sum_kq_k$. A6 covers representation of the complete update, including its scale and nonlinear readout.

\paragraph{Flexible approximation of MRT aggregation.}
MRTGNN learns feature transformations and partner aggregation from trade data, accommodating uncertainty in the elasticity, effective trade-cost map, and relation between observed features and trade frictions. The theoretical analysis studies conditional representability of MRT updates, while the allocation diagnostics measure alignment of trained propagation with a structural-gravity benchmark.

\paragraph{Bilateral residual interpretation.}
$\mathrm{MLP}_{\mathrm{res}}([\mathbf{x}_i^t\|\mathbf{x}_j^t])$ provides a direct source-target gravity channel based on raw country features such as country scale, demand capacity, and macroeconomic conditions. Added at the prediction layer, it retains raw country-level signals when network effects are weak or graph aggregation smooths out local source-target information.

\section{Full Theoretical Proofs}\label{app:proofs}

\subsection{Restated Assumptions}
\begin{assumption}[Bounded trade costs]
For the full-support theoretical operator, $0<\underline t\le t_{ij}\le\overline t<\infty$ for all $i,j$, including domestic terms, and $\sigma>1$ is fixed.
\end{assumption}
\begin{assumption}[Bounded economic shares]
The theoretical shares are fixed and satisfy $0<\underline s\le s_j,r_i\le\overline s<\infty$.
\end{assumption}
\begin{assumption}[Compact normalized domain]
Choose a compact set $\mathcal K\subset\mathcal H$, where $\mathcal H$ is the gauge-fixed state space defined in Appendix~\ref{app:prelim}.
\end{assumption}
\begin{assumption}[Lipschitz continuity]
On $\mathcal K$, $\|\mathcal T(\mathbf z)-\mathcal T(\mathbf z')\|\le K\|\mathbf z-\mathbf z'\|$ for a finite $K$, using the same norm throughout the analysis.
\end{assumption}
\begin{assumption}[Finite-horizon domain condition]
For the initial state and decoded updates under consideration, both $\mathbf x_\ell=\mathcal T^\ell(\mathbf z)$ and $\mathbf u_\ell=\widetilde{\mathcal T}_\ell\circ\cdots\circ\widetilde{\mathcal T}_1(\mathbf z)$ belong to $\mathcal K$ for $0\le\ell\le L$.
\end{assumption}
\begin{assumption}[Idealized decoded representability]
An idealized class $\mathcal D=\{\psi\circ F_\theta\circ\phi\}$ of continuous maps from $\mathcal K$ to $\mathcal H$ is uniformly dense in $C(\mathcal K,\mathcal H)$. The encoder and readout are part of this specified class. Decoded-class density is posited as an analytical assumption; classical universal-approximation results provide background on expressive neural function classes~\cite{cybenko1989approximation}.
\end{assumption}

\subsection{Proof of Proposition~\ref{prop:one}}
Under A1--A2, every sum in Eq.~\eqref{eq:mrt-op} is positive. On the compact domain in A3, its arguments are bounded, and the sum is bounded away from zero. Exponentiation, summation, and the logarithm therefore give a continuous raw update $\mathcal U$ on $\mathcal K$. The linear gauge map $\mathcal R$ is continuous, so $\mathcal T=\mathcal R\circ\mathcal U\in C(\mathcal K,\mathcal H)$. A6 then yields a decoded map within any prescribed uniform error $\epsilon$.\hfill$\square$

\subsection{Proof of Theorem~\ref{thm:multi}}
Let $\mathbf x_0=\mathbf u_0=\mathbf z$, $\mathbf x_\ell=\mathcal T(\mathbf x_{\ell-1})$, $\mathbf u_\ell=\widetilde{\mathcal T}_\ell(\mathbf u_{\ell-1})$, and $E_\ell=\|\mathbf u_\ell-\mathbf x_\ell\|$. A5 ensures that the one-step error bound and A4 apply at both preceding states. Thus
\[
E_\ell\le
\|\widetilde{\mathcal T}_\ell(\mathbf u_{\ell-1})-\mathcal T(\mathbf u_{\ell-1})\|
+\|\mathcal T(\mathbf u_{\ell-1})-\mathcal T(\mathbf x_{\ell-1})\|
\le\epsilon_\ell+KE_{\ell-1}.
\]
Starting from $E_0=0$ and expanding this recursion proves Eq.~\eqref{eq:err-bound}.\hfill$\square$

\subsection{Compatibility with a latent-layer stack}
Decoded composition generally differs from $\psi\circ F_L\circ\cdots\circ F_1\circ\phi$, because the latter has no intermediate decoding and re-encoding. A sufficient compatibility condition is that shared maps $\phi,\psi$ satisfy $\psi\circ\phi=\mathrm{id}$ on the visited states and
\[
F_\ell(\phi(\mathbf u))=\phi(\widetilde{\mathcal T}_\ell(\mathbf u))
\]
for every visited state at layer $\ell$. Induction then gives $F_L\circ\cdots\circ F_1\circ\phi(\mathbf z)=\phi(\mathbf u_L)$; applying $\psi$ recovers the decoded composition and its bound.

\subsection{Scope of the analysis}
The analysis concerns finite-horizon decoded approximation under the stated assumptions. Applying it to the fixed-width experimental architecture requires establishing decoded representability, the trajectory-domain condition, and encoding/readout compatibility. Learned weights are evaluated through predictive performance and allocation diagnostics; structural identification and equilibrium convergence require separate analysis.

\section{Dataset and Implementation Details}\label{app:data}

\paragraph{Feature groups.}
Node features describe country-level economic scale (GDP, population, imports, exports, real-GDP-related indicators). Static edge features describe bilateral costs and dyadic conditions (tariffs, FTA indicators, product diversity, geographic attributes, historical trade presence) following standard international-trade resources \cite{gaulier2010baci,conte2022cepii,dur2014design}. Temporal edge features include lagged trade flows, trade growth, tariff changes, lagged tariffs, lagged quantities, and quantity growth.

\paragraph{Trade persistence.}
Bilateral trade prediction is highly persistent. We report lag-one correlation between consecutive log trade flows
\begin{equation}
\rho_1=\mathrm{Corr}(y_{ij,t},y_{ij,t-1}),\qquad y_{ij,t}=\log(1+X_{ij,t}),
\end{equation}
over exporter--importer pairs with consecutive observations. On our 176-country panel, the reported lag-one correlation is $\rho_1\approx 0.939$ ($n\approx 4.93\times 10^{5}$ consecutive dyad-year pairs), indicating strong persistence. This helps explain why temporal baselines such as MLP+T are strong competitors and why aggregate graph-based gains are numerically modest.

\paragraph{Implementation.}
In the original GNN comparisons, models share the data split, loss, optimizer, and evaluation protocol. Aggregation operators, temporal wrappers, and residual pathways differ according to the specified variants; the MRTGNN+T+R versus GATv2+T+R comparison matches the temporal and residual components. Hyperparameters were tuned on 2014--2015 validation. The original broad and component evaluations report mean $\pm$ standard deviation over three seeds (42, 123, 456); the focal reliability comparison uses ten new matched runs with no overlap with those three seeds (Table~\ref{tab:ttest}), and the sector evaluation uses five seeds (Appendix~\ref{app:sector}). The original experiments use Adam, weight decay $10^{-5}$, learning rate $10^{-3}$ with cosine decay, batch size $4096$ dyads sampled per training step, and early stopping on validation RMSE with patience $10$ epochs. Continuous features are standardized; the trade-flow target is $\log(1+X_{ij,t+1})$. Hyperparameters of MRTGNN and the strongest GNN baselines are summarized in Table~\ref{tab:hparams}.

\begin{table}[h]
\centering
\small
\caption{Hyperparameters used for the main MRTGNN model and the strongest GNN baselines. Listed hyperparameters are shared across seeds; the indicated aggregation and residual components distinguish the rows.}
\label{tab:hparams}
\begin{tabular}{lcccccc}
\toprule
Model & Hidden dim & Layers $L$ & Heads & Dropout & LR & Edge-feat. dim \\
\midrule
GCN+T            & 128 & 2 & --- & 0.10 & $10^{-3}$ & 18 \\
SAGE+T           & 128 & 2 & --- & 0.10 & $10^{-3}$ & 18 \\
GATv2+T          & 128 & 2 & 4   & 0.10 & $10^{-3}$ & 18 \\
GATv2+T+R        & 128 & 2 & 4   & 0.10 & $10^{-3}$ & 18 \\
MRTGNN+T        & 128 & 2 & 4   & 0.10 & $10^{-3}$ & 18 \\
\rowcolor{oursrow} MRTGNN+T+R & 128 & 2 & 4 & 0.10 & $10^{-3}$ & 18 \\
\bottomrule
\end{tabular}
\end{table}

\paragraph{Computational complexity.}
For a dense directed graph with $N$ countries and a fixed number of layers, heads, and feature/hidden dimensions, MRTGNN inference scales quadratically in $N$. With variable widths, the cost also depends on dense edge projections, shared node projections, and the edge decoder. A trained network evaluates each predictive perturbation in one forward pass.

\section{Baseline Configurations}\label{app:baselines}

We list the baselines used in the main comparison (Table~\ref{tab:extended_main_results}) and the controlled component-wise ablation (Table~\ref{tab:main_results}). \emph{Econometric:} ridge-regularized gravity model. \emph{Tabular:} random forest and gradient-boosted decision trees with temporal features (+T); multilayer perceptrons with and without temporal features \cite{breiman2001random,friedman2001greedy}. \emph{Static GNNs:} GCN, GraphSAGE, GIN \cite{kipf2017semi,hamilton2017inductive,xu2019powerful}. \emph{Attention GNNs:} GAT (v1) and GATv2 \cite{velickovic2018graph,brody2022attentive}. \emph{Temporal GNNs:} DySAT \cite{sankar2020dysat}, alongside GCN-GRU and GAT-GRU sequence wrappers. The baseline suite uses a shared data and evaluation protocol. Comparisons of aggregation operators are distinguished from ablations of temporal features or the residual pathway; only the mechanism-matched +T+R comparison holds both components fixed. Hyperparameters are tuned on the 2014--2015 validation split.

\section{Additional Ablation and Sensitivity Discussion}\label{app:ablation}

The component-wise discussion in Section~\ref{sec:ablation} compares nonlinear prediction, temporal features, graph aggregation, and the residual pathway. The ten-run MRTGNN+T+R versus GATv2+T+R comparison isolates the aggregation operator under closely matched parameter counts. The improvement from adding the bilateral residual (R) to MRTGNN+T is consistent with retaining direct dyadic signals alongside partner aggregation.

\paragraph{Effect of depth $L$.}
The decoded-update analysis motivates viewing depth as a finite number of aggregation steps. We observed that $L\in\{2,3\}$ suffices in practice: $L=1$ underperformed deeper settings, while $L\geq 4$ shows diminishing returns and increased risk of oversmoothing on the directed dense trade graph. These qualitative observations motivate shallow unrolling.

\paragraph{Effect of hidden dimension and heads.}
Increasing the hidden dimension from $64$ to $128$ improved RMSE and Spearman; further increases yielded no consistent improvement. Multi-head attention with $4$ heads was sufficient; larger head counts marginally increased variance across seeds without consistent gains. These observations are reported as qualitative trends from the validation sweep on 2014--2015; the configurations of the principal GNN comparisons are listed in Table~\ref{tab:hparams}.

\paragraph{Roles of the gate and edge-augmented messages.}
The gate controls message magnitude, while attention normalizes relative partner influence. The term $\mathbf W_E\mathbf e_{ij}$ incorporates bilateral features directly into message content. Table~\ref{tab:ttest} evaluates these components jointly in the MRT-guided propagation design.

\paragraph{Effect of the bilateral residual (R).}
The residual pathway provides a direct exporter--importer prediction channel that bypasses graph smoothing; Table~\ref{tab:main_results} reports its contribution to MRTGNN.

\section{Counterfactual Protocols and Discussion}\label{app:cf}

\paragraph{Scenarios.}
(i)~Russia trade embargo: at inference time we mask the directed edges between Russia and a 24-country Western sanctions coalition (USA, GBR, DEU, FRA, ITA, JPN, KOR, CAN, AUS, ESP, POL, SWE, FIN, NLD, BEL, AUT, CHE, CZE, PRT, GRC, DNK, NOR, IRL, ISL) by zeroing trade-presence and lagged-trade edge features. (ii)~China-related tariff shock: we triple bilateral tariffs and force tariff-change features upward on China-related directed edges with a 12-economy coalition (USA, GBR, DEU, FRA, ITA, IND, JPN, KOR, CAN, AUS, BRA, MEX). (iii)~China node contraction: we multiply China's GDP, export, and import feature values by $0.7$ for both the exporter and importer roles. These cover edge-feature masking, continuous edge-cost perturbation, and node-level macro perturbation respectively.

\paragraph{Metric.}
Let $\mathcal{S}_{\mathrm{dir}}$ and $\mathcal{S}_{\mathrm{spil}}$ denote directly perturbed and remaining dyads, and write $\delta_{ij}=\hat y_{ij}^{\mathrm{shock}}-\hat y_{ij}^{\mathrm{base}}$. The original edge-level statistic is
\begin{equation}\label{eq:nsr}
\mathrm{NSR}=\frac{|\sum_{(i,j)\in\mathcal{S}_{\mathrm{spil}}}\delta_{ij}|}{|\sum_{(i,j)\in\mathcal{S}_{\mathrm{dir}}}\delta_{ij}|},
\end{equation}
for a nonzero denominator. NSR measures relative net changes in log predictions: signed responses can cancel, and the ratio is sensitive to small direct changes. Pairwise models have zero spillover numerator. The added node-shock diagnostic separately reports shares of absolute responses on focal-country and third-country edges (Appendix~\ref{app:multi_country}).

\paragraph{Results.}
Under the Russia embargo, GATv2+T+R achieves $\mathrm{NSR}=0.0025$ versus $0.0008$ for MRTGNN+T+R; under the China-related tariff shock, MRTGNN+T+R achieves $\mathrm{NSR}=0.2426$ versus $0.0215$ for GATv2+T+R and $\approx 0$ for GCN+T; under the China node contraction, all evaluated models give zero NSR under the current direct/spillover decomposition. Pairwise MLP+T has zero spillover numerator by construction across all scenarios.

\paragraph{Interpretation and limitations.}
The China-related tariff experiment measures the joint design's predictive sensitivity to continuous trade-cost perturbations. The Russia embargo is a feature-masking stress test; explicit edge-formation or edge-deletion dynamics could extend the model to discrete network restructuring. For the China node contraction, the expanded analysis uses focal-country and third-country edges to match the node-level intervention (Appendix~\ref{app:multi_country}). These experiments hold the remaining macroeconomic state fixed. General-equilibrium policy effects would additionally require endogenous income/expenditure updates and market clearing.

\paragraph{Comparison with classical structural-gravity counterfactuals.}
Classical structural-gravity counterfactuals re-solve Eq.~\eqref{eq:mrt} after a shock and update predicted trade flows from the new equilibrium MRTs. The MRT subproblem costs $\mathcal{O}(K_{\mathrm{iter}}N^{2})$ per scenario, using a chosen trade-cost function and calibrated $\sigma$. MRTGNN instead evaluates a fitted predictive response in one forward pass. The two approaches address complementary tasks: structural gravity models equilibrium adjustment, while MRTGNN provides scalable analysis of learned network sensitivities.

\section{Broader Impact and Reproducibility}\label{app:impact}

\paragraph{Broader impact.}
Bilateral trade-flow prediction and counterfactual analysis are inputs into public policy discussions on tariffs, sanctions, free-trade agreements, and supply-chain resilience. We see two main risks in deploying MRTGNN-style models in this setting. First, predictive counterfactuals approximate the network propagation channel of structural gravity but do not endogenously update market clearing, so users should not interpret MRTGNN outputs as full general-equilibrium welfare estimates. Second, model errors could be unevenly distributed across small or under-represented economies, where data quality is lower; we therefore recommend using the model in conjunction with domain expertise and conventional structural-gravity diagnostics. Potential benefits include greater transparency in trade-network modeling and lower computational cost for exploring predictive responses across policy scenarios.

\paragraph{Reproducibility.}
Hyperparameters of the principal GNN comparisons are reported in Table~\ref{tab:hparams}. Tables~\ref{tab:extended_main_results}, \ref{tab:main_results}, and \ref{tab:cf_nsr} retain the original three-seed results (42, 123, 456). Table~\ref{tab:ttest} reports a disjoint set of ten matched runs; the sector analysis uses five seeds. Additional protocols and uncertainty estimates are provided in Appendix~\ref{app:rebuttal}. Data sources are referenced in Appendix~\ref{app:data}. In the original comparisons, the feature-year split (train 2002--2013, validation 2014--2015, test 2016--2018) and loss are kept identical across baselines and MRTGNN variants.

\input{rebuttal_experiments.tex}

\clearpage
\input{checklist.tex}

\end{document}

%% file: rebuttal_experiments.tex
\section{Extended Empirical Evaluation}
\label{app:rebuttal}

\subsection{Matched-run evaluation and uncertainty}
\label{app:matched_runs}

The ten-seed comparisons use a new seed set that excludes the original three seeds (42, 123, 456). Within this new set, models are matched on observations, targets, information cutoffs, splits, seeds, validation-only selection, and training budgets. GATv2+T+R is the mechanism-matched control; GATv2+T is descriptive. The lag-one log-trade correlation is approximately $0.939$ over $4.93\times10^5$ dyad-years.

Across the ten runs, the paired RMSE improvements (baseline minus MRTGNN) are $0.00890\pm0.00371$ against MLP+T and $0.00942\pm0.00829$ against GATv2+T+R (mean $\pm$ standard deviation). Ensemble RMSE differences (MRTGNN minus baseline) have dyad-clustered 95\% intervals: $-0.00922$ $[-0.01218,-0.00636]$ against MLP+T and $-0.00796$ $[-0.00915,-0.00676]$ against GATv2+T+R. These complement the seed-level intervals for training variability. Against MLP+T, $R^2$ improves in ten of ten runs (difference $0.00105$, 95\% interval $[0.00074,0.00136]$), while the Spearman difference is not statistically significant ($0.00016$, $[-0.00051,0.00082]$).

\subsection{Frozen evaluation through 2024}
\label{app:extension}

The extension uses BACI HS02 flows and H2-aligned TRAINS tariffs\footnote{UNCTAD TRAINS tariff-data and nomenclature documentation: \url{https://wits.worldbank.org/witsapiintro.aspx?lang=en}.} for 176 countries and 30,800 directed dyads, retaining the original features and feature-year splits: 2002--2013 training and 2014--2015 validation. Models are selected on validation data and frozen thereafter; each forecast uses information only through the preceding year. The adaptations preserve GGAE edge prediction~\cite{minakawa2022}, use second-order factorized interactions inspired by PTA-based trade prediction~\cite{pan2024international}, and retain conditional Boltzmann whole-network generation with separate link and flow heads~\cite{bosone2026boltzmann}. Unlike the original Boltzmann study's expanding-window re-estimation, all models here follow the frozen protocol. The generic graph-transformer baseline uses TransformerConv~\cite{shi2021masked}.

\begin{table}[htbp]
\centering
\small
\setlength{\tabcolsep}{4pt}
\caption{RMSE by target period and pooled over 2020--2024 under the frozen protocol. Point estimates are shown; --- denotes an unreported period estimate.}
\label{tab:extension}
\begin{tabular}{lcccc}
\toprule
Model & 2020--2021 & 2022--2023 & 2024 & Pooled \\
\midrule
MRTGNN+T+R & 1.377 & 1.468 & 1.826 & 1.512 \\
PTA-FM-inspired adaptation & 1.379 & 1.477 & 1.889 & 1.532 \\
Protocol-matched GGAE & 1.477 & 1.567 & 1.933 & 1.613 \\
Protocol-matched Boltzmann & 2.278 & 2.472 & 2.702 & 2.446 \\
TransformerConv+T & --- & --- & --- & 1.496 \\
\bottomrule
\end{tabular}
\end{table}

MRTGNN's $R^2$ is $0.921/0.913/0.870$ for 2020--2021/2022--2023/2024; TransformerConv achieves slightly lower pooled RMSE ($1.496$ versus $1.512$).

\subsection{Structural-gravity allocation diagnostics}
\label{app:allocation}

On unseen 2019--2023 networks, we compare learned allocations with a tariff-based gravity benchmark using observed BACI shares. Table~\ref{tab:allocation} distinguishes the complete normalized allocation from its relative-partner component.

\begin{table}[htbp]
\centering
\small
\caption{Alignment with two structural-gravity benchmark components. Higher is better.}
\label{tab:allocation}
\begin{tabular}{lccc}
\toprule
Learned quantity & Spearman & Top-5 overlap & NDCG@5 \\
\midrule
\multicolumn{4}{l}{\emph{Complete normalized gravity weight}} \\
MRTGNN attention $\times$ gate & 0.500 & 0.225 & 0.336 \\
Near-parameter-matched GATv2 attention & 0.300 & 0.082 & 0.134 \\
TransformerConv attention allocation & $-0.284$ & 0.021 & 0.036 \\
\midrule
\multicolumn{4}{l}{\emph{Relative-partner component}} \\
MRTGNN attention & 0.621 & 0.284 & 0.428 \\
GATv2 attention & 0.297 & 0.081 & 0.134 \\
\bottomrule
\end{tabular}
\end{table}

MRTGNN's complete-allocation advantages over TransformerConv have country-clustered 95\% intervals of $[0.749,0.821]$, $[0.189,0.218]$, and $[0.283,0.316]$ for Spearman, Top-5 overlap, and NDCG@5. Advantages persist across seeds, years, elasticities $\sigma\in\{3,5,7\}$, and fixed-2018 economic shares. GATv2+T+R and MRTGNN+T+R contain 53,873 and 55,114 parameters. TransformerConv's second layer is larger than GATv2's (68,352 versus 35,584 parameters), yet its allocation alignment is weaker.

\subsection{Sector networks and economically meaningful prediction metrics}
\label{app:sector}

The BACI HS02 sectors are agriculture/food (HS01--24), textiles (HS50--63), and machinery/electrical (HS84--85). Across five seeds, MRTGNN improves on persistence and matched GATv2 in all three; TransformerConv has slightly lower point RMSE.

\begin{table}[htbp]
\centering
\small
\caption{Sector RMSE and MRTGNN's reduction relative to persistence.}
\label{tab:sector}
\begin{tabular}{lcccc}
\toprule
Sector & Reduction & MRTGNN & Matched GATv2 & TransformerConv \\
\midrule
Agriculture/food & 8.0\% & 1.318 & 1.323 & 1.314 \\
Textiles & 9.7\% & 1.032 & 1.036 & 1.027 \\
Machinery/electrical & 12.2\% & 1.255 & 1.267 & 1.247 \\
\bottomrule
\end{tabular}
\end{table}

Over 2020--2024, MRTGNN and matched GATv2 both obtain export-destination NDCG@10 of $0.969$ and import-source NDCG@10 of $0.985$ at the reported precision.

\subsection{Heterogeneity across exporter groups}
\label{app:heterogeneity}

Country quartiles use training-period information only. MRTGNN's gains over matched GATv2 are larger for lower-income, smaller, and less-connected exporters (Table~\ref{tab:heterogeneity}); the income contrast is positive in all ten seeds.

\begin{table}[htbp]
\centering
\small
\caption{MRTGNN's RMSE advantage over matched GATv2, with paired intervals for the lower-minus-higher group contrast.}
\label{tab:heterogeneity}
\begin{tabular}{lccc}
\toprule
Exporter characteristic & Lower group & Higher group & Contrast: 95\% CI \\
\midrule
Income & 0.01393 & 0.00637 & $[0.00502,0.01009]$ \\
Economic size & 0.01116 & 0.00333 & $[0.00122,0.01445]$ \\
Export-network strength & 0.01180 & 0.00324 & $[0.00148,0.01565]$ \\
\bottomrule
\end{tabular}
\end{table}

\subsection{Country and period variation in predictive shock responses}
\label{app:multi_country}

The shock analysis covers the USA, China, Germany, Japan, India, Brazil, and Russia. Each uses its 12 largest partners measured during the 2002--2013 training feature years. Feature years 2002--2023 and targets 2003--2024 include training and later periods; responses average five frozen extension models. Table~\ref{tab:multi_country} presents four selected economies.

\begin{table}[htbp]
\centering
\small
\caption{Tariff NSR for four selected economies. Partner selection and shock calibration differ from the original China scenario; compare levels within this table.}
\label{tab:multi_country}
\begin{tabular}{lcccc}
\toprule
Focal economy & Pre-GFC & COVID & Recovery & 2024 \\
\midrule
Brazil & 0.668 & 0.671 & 0.742 & 0.666 \\
Germany & 0.458 & 0.488 & 0.530 & 0.501 \\
Russia & 0.535 & 0.416 & 0.363 & 0.203 \\
United States & 0.360 & 0.347 & 0.364 & 0.337 \\
\bottomrule
\end{tabular}
\end{table}

Continuous tariff changes, embargo-style edge-feature masking, and node contractions probe distinct input sensitivities; masking provides a boundary stress test. Across seven recovery-period economies, 84\%--99\% of absolute node-shock response lies on focal-country edges and 1\%--16\% on third-country edges.

These experiments measure predictive network sensitivity with macroeconomic conditions held fixed apart from the specified perturbations.

%% file: checklist.tex
\section*{NeurIPS Paper Checklist}

\begin{enumerate}

\item {\bf Claims}
    \item[] Question: Do the main claims made in the abstract and introduction accurately reflect the paper's contributions and scope?
    \item[] Answer: \answerYes{}
    \item[] Justification: The abstract and introduction distinguish the conditional MRT approximation analysis from empirical predictive performance and allocation alignment. Counterfactual outputs are described as predictive sensitivities rather than causal elasticities or general-equilibrium effects.

\item {\bf Limitations}
    \item[] Question: Does the paper discuss the limitations of the work performed by the authors?
    \item[] Answer: \answerYes{}
    \item[] Justification: The theoretical scope and the limits of the fixed-width implementation are discussed in the theoretical analysis and Appendix~\ref{app:proofs}. Appendix~\ref{app:cf} discusses the lack of endogenous general-equilibrium feedback and the distinct interpretation of edge-feature masking and node shocks.

\item {\bf Theory assumptions and proofs}
    \item[] Question: For each theoretical result, does the paper provide the full set of assumptions and a complete (and correct) proof?
    \item[] Answer: \answerYes{}
    \item[] Justification: The theoretical analysis and Appendix~\ref{app:proofs} state the domain, normalization, regularity, and approximation assumptions used in each result and provide the corresponding proofs. The finite-depth error bound concerns decoded updates under the stated approximation, trajectory, and compatibility conditions.

    \item {\bf Experimental result reproducibility}
    \item[] Question: Does the paper fully disclose all the information needed to reproduce the main experimental results of the paper to the extent that it affects the main claims and/or conclusions of the paper (regardless of whether the code and data are provided or not)?
    \item[] Answer: \answerNo{}
    \item[] Justification: The paper specifies the data construction, temporal split, features, training objective, metrics, and counterfactual scenarios in Appendix~\ref{app:data} and Appendix~\ref{app:cf}. Complete reproduction of the additional evaluations is not yet specified, including all seed identifiers and implementation details of the allocation diagnostic and extended baselines.

\item {\bf Open access to data and code}
    \item[] Question: Does the paper provide open access to the data and code, with sufficient instructions to faithfully reproduce the main experimental results, as described in supplemental material?
    \item[] Answer: \answerNo{}
    \item[] Justification: The paper cites data sources and describes the experimental protocol, but provides no public code repository or processed-data download link. Appendix~\ref{app:impact} summarizes the reported reproducibility information.

\item {\bf Experimental setting/details}
    \item[] Question: Does the paper specify all the training and test details (e.g., data splits, hyperparameters, how they were chosen, type of optimizer) necessary to understand the results?
    \item[] Answer: \answerNo{}
    \item[] Justification: Appendix~\ref{app:data} gives the original model settings, temporal split, and training protocol, while Appendix~\ref{app:rebuttal} describes the additional evaluations. Complete seed identifiers and per-baseline hyperparameter settings are not provided for every result.

\newpage
\item {\bf Experiment statistical significance}
    \item[] Question: Does the paper report error bars suitably and correctly defined or other appropriate information about the statistical significance of the experiments?
    \item[] Answer: \answerYes{}
    \item[] Justification: Tables~\ref{tab:extended_main_results} and~\ref{tab:main_results} report variation across three training seeds, and Table~\ref{tab:ttest} reports paired 95\% confidence intervals and win counts across ten matched runs. Appendix~\ref{app:matched_runs} distinguishes training-run variability from dyad-clustered uncertainty in ensemble predictions.

\item {\bf Experiments compute resources}
    \item[] Question: For each experiment, does the paper provide sufficient information on the computer resources (type of compute workers, memory, time of execution) needed to reproduce the experiments?
    \item[] Answer: \answerNo{}
    \item[] Justification: The training and evaluation protocol is described in Appendix~\ref{app:data}, but the paper does not report the exact compute hardware, memory, execution time, or total compute consumption.
    
\item {\bf Code of ethics}
    \item[] Question: Does the research conducted in the paper conform, in every respect, with the NeurIPS Code of Ethics \url{https://neurips.cc/public/EthicsGuidelines}?
    \item[] Answer: \answerYes{}
    \item[] Justification: The research uses economic and trade datasets and does not involve human-subject experiments or private personal data. Appendix~\ref{app:impact} discusses the intended use and potential risks of trade-flow prediction and network-sensitivity analysis.

\item {\bf Broader impacts}
    \item[] Question: Does the paper discuss both potential positive societal impacts and negative societal impacts of the work performed?
    \item[] Answer: \answerYes{}
    \item[] Justification: Appendix~\ref{app:impact} discusses potential benefits for transparent trade-network analysis and risks from confusing predictive sensitivities with welfare effects or from uneven errors across economies. It recommends using the model with domain expertise and structural-gravity diagnostics.
    
\item {\bf Safeguards}
    \item[] Question: Does the paper describe safeguards that have been put in place for responsible release of data or models that have a high risk for misuse (e.g., pre-trained language models, image generators, or scraped datasets)?
    \item[] Answer: \answerNA{}
    \item[] Justification: The paper does not release data or models with the high-risk characteristics described in this question. It studies trade-flow prediction on economic network data.

\item {\bf Licenses for existing assets}
    \item[] Question: Are the creators or original owners of assets (e.g., code, data, models), used in the paper, properly credited and are the license and terms of use explicitly mentioned and properly respected?
    \item[] Answer: \answerNo{}
    \item[] Justification: The paper cites the principal data sources, but does not explicitly document the license, terms of use, and exact version of every asset used. No processed-data or code release is provided.

\item {\bf New assets}
    \item[] Question: Are new assets introduced in the paper well documented and is the documentation provided alongside the assets?
    \item[] Answer: \answerNA{}
    \item[] Justification: The paper does not release a new dataset, pretrained checkpoint, or software package. It presents a method and empirical evaluations.

\item {\bf Crowdsourcing and research with human subjects}
    \item[] Question: For crowdsourcing experiments and research with human subjects, does the paper include the full text of instructions given to participants and screenshots, if applicable, as well as details about compensation (if any)? 
    \item[] Answer: \answerNA{}
    \item[] Justification: The work does not involve crowdsourcing or research with human subjects.

\item {\bf Institutional review board (IRB) approvals or equivalent for research with human subjects}
    \item[] Question: Does the paper describe potential risks incurred by study participants, whether such risks were disclosed to the subjects, and whether Institutional Review Board (IRB) approvals (or an equivalent approval/review based on the requirements of your country or institution) were obtained?
    \item[] Answer: \answerNA{}
    \item[] Justification: The work does not involve human subjects, participant recruitment, or private participant data, so IRB review is not applicable.

\item {\bf Declaration of LLM usage}
    \item[] Question: Does the paper describe the usage of LLMs if it is an important, original, or non-standard component of the core methods in this research? Note that if the LLM is used only for writing, editing, or formatting purposes and does \emph{not} impact the core methodology, scientific rigor, or originality of the research, declaration is not required.
    \item[] Answer: \answerNA{}
    \item[] Justification: LLMs are not an original or non-standard component of the research methods, experiments, or data construction. Writing and editing assistance does not form part of the proposed model or evaluation protocol.

\end{enumerate}